\documentclass[conference]{IEEEtran}
\usepackage[T1]{fontenc}
\usepackage[utf8]{inputenc}
\usepackage{cite}
\usepackage{amsmath,amssymb}
\usepackage{graphicx,booktabs,tabularx,array}
\usepackage{tikz}
\usetikzlibrary{arrows.meta}
\definecolor{ink}{HTML}{20344A}
\definecolor{muted}{HTML}{647489}
\definecolor{line}{HTML}{CAD4DF}
\definecolor{panel}{HTML}{FAFBFD}
\definecolor{neutral}{HTML}{F1F4F7}
\definecolor{base}{HTML}{3B6D98}
\definecolor{basePale}{HTML}{EAF0F7}
\definecolor{append}{HTML}{207D6C}
\definecolor{appendPale}{HTML}{E7F3EF}
\definecolor{rebuild}{HTML}{895775}
\definecolor{rebuildPale}{HTML}{F4EAF0}
\definecolor{lora}{HTML}{A86D17}
\definecolor{loraPale}{HTML}{FBF0DB}
\definecolor{train}{HTML}{6A5A8E}
\definecolor{trainPale}{HTML}{F0ECF7}
\usepackage{microtype}
\usepackage{xurl}
\usepackage[hidelinks]{hyperref}
\hypersetup{pdftitle={SindhiLLM: Continued Pretraining, Supervised Fine-Tuning, and Vocabulary Compatibility in Adapting TinyLlama to Sindhi},pdfauthor={Mubashir Ali Jamali and Danish Mahdi},pdfkeywords={Sindhi, low-resource language, TinyLlama, continued pretraining, supervised fine-tuning, vocabulary compatibility}}
\newcolumntype{Y}{>{\raggedright\arraybackslash}X}
\newcommand{\code}[1]{\texttt{#1}}
\newcommand{\artifact}[1]{\mbox{\texttt{\small #1}}}
\newcommand{\doiref}[1]{\href{https://doi.org/#1}{\nolinkurl{#1}}}
\usepackage{etoolbox}
\patchcmd{\abstract}{---\relax}{.\enspace}{}{}
\title{\fontsize{19.5}{23.4}\selectfont SindhiLLM: Continued Pretraining, Supervised Fine-Tuning,\\
and Vocabulary Compatibility in Adapting TinyLlama to Sindhi}

\author{\IEEEauthorblockN{Mubashir Ali Jamali}
\IEEEauthorblockA{\textit{Independent Researcher}\\
\href{mailto:jamalimubashirali@gmail.com}{\nolinkurl{jamalimubashirali@gmail.com}}}
\and
\IEEEauthorblockN{Danish Mahdi}
\IEEEauthorblockA{\textit{NED University of Engineering \& Technology}\\
\href{mailto:Mahdi.pg4600942@cloud.neduet.edu.pk}{\nolinkurl{Mahdi.pg4600942@cloud.neduet.edu.pk}}}}
\begin{document}
\maketitle

\begin{abstract}
SindhiLLM adapts TinyLlama-1.1B to Sindhi through continued pretraining, or CPT, on text from 3.91 million rows and supervised fine-tuning, or SFT, on 155,136 instructions. Both used low-rank adaptation and a rebuilt 42,681-entry vocabulary. From pretrained TinyLlama to SFT, classifiers fitted to frozen representations improved from 0.8605 to 0.9298 macro F1 for news and from 0.7066 to 0.7988 for sentiment, mostly by CPT. The natural language inference probe remained below baseline. Under prompting, the SFT checkpoint scored 0.1455 macro F1 for news and zero for sentiment and inference. Factual question answering reached 0.2406 token F1 with zero exact matches. Translation and transliteration reached 7.61 and 8.09 chrF++. Source overlap limits interpretation of news perplexity, sentiment and factual answers. HellaSwag normalized accuracy fell from 60.7\% to 28.9\% after CPT. The tokenizer's role in this decline remains unresolved. On 200 Sindhi documents, Original averaged 5.20 tokens per word and Rebuilt 1.22. Rebuilt preserved one original ID. Evaluated without model training, the equally large Append-only vocabulary preserved all 32,000 original IDs and used 13.6\% fewer tokens than Original on average across 300 Sindhi excerpts.
\end{abstract}

\section{Introduction}
Sindhi is a low-digital-resource South Asian language spoken widely in Pakistan's province of Sindh and by communities in parts of India \cite{pbs2023sindh,bauer2025ud}. Annotated corpora and pretrained language resources for Sindhi remain scarce \cite{bauer2025ud}. Adapting an existing language model offers a practical way to study what Sindhi text and instruction examples can teach a small model. SindhiLLM starts from TinyLlama, a pretrained decoder with 1.1 billion parameters \cite{tinyllama2024}. Continued pretraining, or CPT, trains the model to predict the next token in Sindhi text. Supervised fine-tuning, or SFT, then trains it to produce responses to instructions.

The first research question is how Sindhi classification, generation and English performance change from the pretrained model through CPT and SFT. The second asks how the vocabulary used for adaptation compares with TinyLlama's original vocabulary in token count, reconstruction of the input text and the token assigned to each embedding index. Base denotes the pretrained model with its Original 32,000-entry tokenizer. Both adapted checkpoints use Rebuilt, a 42,681-entry vocabulary. Append-only denotes a second vocabulary of the same size, evaluated on tokenization alone.

SindhiLLM makes three contributions. First, it tracks classification, generation, language modeling and English retention through CPT and SFT, with separate tests of classification from hidden states and classification by prompting. Second, it compares Rebuilt and Append-only with Original on identical inputs to measure fragmentation, reconstruction and preservation of token IDs. Third, it provides a tokenizer evaluation protocol that measures length, tests exact reconstruction and checks the token assigned to every pretrained embedding row.

\section{Related Work}
\subsection{Continued Pretraining and Instruction Tuning}
Continued pretraining transfers a model to a language using raw text, while instruction tuning supplies examples of the response a user expects. Tejaswi et al. found that the effects of continued pretraining and vocabulary extension depend on both the language and the starting model \cite{tejaswi2024}. Across nine Indian languages, Nag et al. evaluated how the choice of training texts and additional tokens affects generation after CPT \cite{nag2025cpt}. Sainz et al. compared adaptation sequences for Basque and found that the choice between a base and an instruction-tuned starting model affected downstream performance \cite{sainz2025basque}.

Aya documents multilingual instruction data, and IndicLLMSuite describes data pipelines for pretraining and instruction tuning in Indian languages \cite{aya2024,indic2024}. For evaluation, a supervised probe measures which labels a classifier can recover from an internal representation \cite{belinkovprobe}. A prompt makes the task part of the input and maps the resulting text to a prediction \cite{liuprompt}. Both evaluations are applied at each SindhiLLM checkpoint.

\subsection{Sindhi Corpora and Models}
Sindhi corpus construction and named entity recognition resources predate recent generative language models \cite{ali2019,siner2020}. Bauer et al. developed a dependency treebank, embeddings and an annotation pipeline for Sindhi \cite{bauer2025ud}. More recently, Sindhi instruction tuning has been evaluated on culturally grounded tasks \cite{mehak2026}. The Sindhi-Qwen2.5-7B model card names the SindhiLLM corpus among its training sources \cite{qwenreuse}.

Research on Sindhi also quantifies differences in token cost across languages \cite{siddiqui2026} and compares dedicated tokenizers \cite{junejo2026,nawaz2026}. Kaleem includes Sindhi in a six-language study of vocabulary extension with matched fine-tuning and cites the SindhiLLM tokenizer \cite{kaleem2026}. Nawaz et al. evaluate the project tokenizer alongside thirteen others and independently document character loss during decoding \cite{nawaz2026}. SindhiLLM adds a trajectory through two training stages for a 1.1B model and an audit of the vocabulary that those checkpoints actually used.

\subsection{Tokenization and Vocabulary Transfer}
Vocabulary coverage varies across languages \cite{rust2021,petrov2023}. Schmidt et al. show that compression alone is an incomplete criterion for choosing a tokenizer \cite{schmidt2024}. Dagan et al. and subsequent comparisons examine interactions among tokenizer construction, base models and training data \cite{dagan2024,dobler2024,yamaguchi2026,lin2025}. These interactions matter when an existing embedding row changes its token assignment.

WECHSEL, FOCUS and trans-tokenization transfer information from pretrained embeddings into a new vocabulary \cite{wechsel2022,focus2023,remy2024}. Purason et al. extend byte pair encoding, or BPE, from an existing vocabulary \cite{purason2026}. Jiang et al. study embedding relearning after tokenizer replacement and include Sindhi in their evaluation \cite{jiang2026}. The present audit tests whether the initialization used by the training recipe was consistent with the resulting token identities.

\section{Dataset}
\subsection{Pretraining Corpus}
\noindent\artifact{sindhi-pretraining-corpus-part1} contains 3,964,847 rows \cite{hfraw}. The collection log assigns 3,644,456 rows to Sindhi sources and 320,391 to English Wikipedia, or 91.92\% and 8.08\% by row before instruction filtering. These shares describe source membership. Individual rows can contain multiple languages. Sindhi sources include mC4, FineWeb2, Glot500, Wikipedia, Encyclopedia Sindhiana, Kawish and other newspapers, literary and legal texts, and instruction data. A single spelling resource accounts for 2,296,371 rows, or 57.9\% of the collection \cite{projectnotebooks}.

During cleaning, Sindhi candidates had to contain at least ten words and 60 characters and pass a script heuristic. The pipeline removed URLs and navigation text, normalized whitespace, and removed duplicate prefixes using the first 400 cleaned characters. English Wikipedia rows bypassed the Sindhi filter. Next, question and answer markers identified 52,252 instruction rows to set aside, leaving 3,912,595 rows for CPT. The Rebuilt tokenizer encoded these rows with an end of sequence marker between records. Packing discarded the incomplete tail of each processing batch and produced 374,936 sequences of 2,048 tokens in the training dataset \cite{hfpacked}. The 767,868,928 stored positions describe the dataset before training and resumption.

\subsection{Instruction and Evaluation Data}
For SFT, the mixture combines project instruction sources \cite{hfsft}, Sindhi Alpaca \cite{sindhialpaca}, the Sindhi Translation-Assisted Chain-of-Thought collection, abbreviated TaCo \cite{taco}, and up to 100,000 records from the Sindhi subset of Aya \cite{aya2024,ayasplit}. TaCo supplies the Sindhi answer from each multilingual response. Exact prompt and answer pairs were deduplicated before a seeded 2\% validation split, yielding 155,136 training and 3,167 validation examples. The preparation script selects eligible instruction records from the set-aside corpus and combines them with the other sources before deduplication.

For the supervised probes, Daily Wakka news has six topic labels and 706 training and 203 test items \cite{newsdata}. The Sindhi sentiment dataset has three labels and 3,182 training and 884 test items \cite{sentdata}. The Sindhi natural language inference dataset, abbreviated NLI, has three labels, 20,000 training pairs and 10,000 test pairs \cite{nlidata}. For question answering, abbreviated QA, the Sindhi Factual QA dataset supplies 99 items \cite{qadata}. Translation uses 200 English to Sindhi pairs \cite{transdata}, and transliteration uses 200 Roman to Sindhi pairs \cite{romandata}. The language modeling sample contains 500 articles drawn from the Awami Awaz and Sindh Express news collections \cite{newsarchive}.

\section{Methodology}\label{sec:method}
\begin{figure*}[!t]
\centering
\resizebox{\textwidth}{!}{%
\begin{tikzpicture}[x=1cm,y=-1cm]
\path[use as bounding box] (-.04,-.04) rectangle (18.04,12.24);
\draw[draw=line,fill=panel,line width=0.55pt,rounded corners=5pt] (0,0) rectangle (18,5.05);
\fill[ink] (0.42,0.4) circle (.17cm);
\node[anchor=center,inner sep=0pt,text=white,align=center,font={\fontfamily{phv}\fontsize{8.4}{9.91}\selectfont\bfseries}] at (0.42,0.4) {a};
\node[anchor=west,inner sep=0pt,text=ink,align=center,font={\fontfamily{phv}\fontsize{10.1}{11.92}\selectfont\bfseries}] at (0.75,0.4) {Training TinyLlama for Sindhi};
\node[anchor=east,inner sep=0pt,text=muted,align=center,font={\fontfamily{phv}\fontsize{7.8}{9.20}\selectfont}] at (17.68,0.4) {TinyLlama 1.1B};
\draw[draw=base,fill=white,line width=0.6pt,rounded corners=1.3pt] (0.87,1.08) rectangle (1.9500000000000002,2.24);
\draw[draw=base,fill=white,line width=0.6pt,rounded corners=1.3pt] (0.81,1.14) rectangle (1.8900000000000001,2.3);
\draw[draw=base,fill=white,line width=0.6pt,rounded corners=1.3pt] (0.75,1.2) rectangle (1.83,2.36);
\draw[draw=base,line width=0.55pt,line join=round] (0.9,1.432) -- (1.407,1.432);
\draw[draw=base,line width=0.55pt,line join=round] (0.9,1.6523999999999999) -- (1.5162,1.6523999999999999);
\draw[draw=base,line width=0.55pt,line join=round] (0.9,1.8728) -- (1.3290000000000002,1.8728);
\draw[draw=base,line width=0.55pt,line join=round] (0.9,2.0932) -- (1.4694,2.0932);
\node[anchor=center,inner sep=0pt,text=ink,align=center,font={\fontfamily{phv}\fontsize{9.4}{11.09}\selectfont\bfseries}] at (1.32,2.72) {Sindhi corpus};
\node[anchor=center,inner sep=0pt,text=muted,align=center,font={\fontfamily{phv}\fontsize{8.5}{10.03}\selectfont}] at (1.32,3.1) {3,964,847 rows};
\draw[draw=ink,line width=0.65pt,line join=round,-{Latex[length=3.8pt,width=3.2pt]},shorten >=1pt] (2.02,1.82) -- (2.66,1.82);
\draw[draw=base,fill=white,line width=0.55pt,rounded corners=3pt] (2.7,1.19) rectangle (5.25,2.3899999999999997);
\node[anchor=center,inner sep=0pt,text=ink,align=center,font={\fontfamily{phv}\fontsize{8.5}{10.03}\selectfont\bfseries}] at (3.975,1.58) {Filter\\instruction rows};
\node[anchor=center,inner sep=0pt,text=muted,align=center,font={\fontfamily{phv}\fontsize{7.2}{8.50}\selectfont}] at (3.975,2.18) {3,912,595 CPT rows};
\draw[draw=muted,line width=0.65pt,line join=round,-{Latex[length=3.8pt,width=3.2pt]},shorten >=1pt] (3.975,2.4) -- (3.975,3.26);
\draw[draw=line,fill=neutral,line width=0.55pt,rounded corners=3pt] (2.7,3.3) rectangle (5.25,4.14);
\node[anchor=center,inner sep=0pt,text=muted,align=center,font={\fontfamily{phv}\fontsize{8.3}{9.79}\selectfont}] at (3.975,3.72) {52,252 rows\\set aside};
\draw[draw=ink,line width=0.65pt,line join=round,-{Latex[length=3.8pt,width=3.2pt]},shorten >=1pt] (5.25,1.82) -- (5.65,1.82);
\draw[draw=rebuild,fill=rebuildPale,line width=0.45pt,rounded corners=3pt] (5.66,0.82) rectangle (8.7,1.22);
\node[anchor=center,inner sep=0pt,text=rebuild,align=center,font={\fontfamily{phv}\fontsize{6.9}{8.14}\selectfont\bfseries}] at (7.18,1.02) {Rebuilt: 42,681 entries};
\draw[draw=rebuild,fill=white,line width=0.55pt,rounded corners=3pt] (5.66,1.42) rectangle (8.7,2.4);
\node[anchor=center,inner sep=0pt,text=ink,align=center,font={\fontfamily{phv}\fontsize{9.2}{10.86}\selectfont\bfseries}] at (7.18,1.69) {Tokenize + pack};
\draw[draw=white,fill=rebuild,line width=0.3pt,rounded corners=0.65pt] (5.92,1.96) rectangle (6.3116666666666665,2.14);
\node[anchor=center,inner sep=0pt,text=white,align=center,font={\fontfamily{phv}\fontsize{7.7}{9.09}\selectfont}] at (6.1163333333333325,2.05) {};
\draw[draw=white,fill=rebuild,line width=0.3pt,rounded corners=0.65pt] (6.346666666666667,1.96) rectangle (6.738333333333333,2.14);
\node[anchor=center,inner sep=0pt,text=white,align=center,font={\fontfamily{phv}\fontsize{7.7}{9.09}\selectfont}] at (6.542999999999999,2.05) {};
\draw[draw=white,fill=rebuild,line width=0.3pt,rounded corners=0.65pt] (6.773333333333333,1.96) rectangle (7.165,2.14);
\node[anchor=center,inner sep=0pt,text=white,align=center,font={\fontfamily{phv}\fontsize{7.7}{9.09}\selectfont}] at (6.969666666666666,2.05) {};
\draw[draw=white,fill=rebuild,line width=0.3pt,rounded corners=0.65pt] (7.2,1.96) rectangle (7.591666666666667,2.14);
\node[anchor=center,inner sep=0pt,text=white,align=center,font={\fontfamily{phv}\fontsize{7.7}{9.09}\selectfont}] at (7.396333333333333,2.05) {};
\draw[draw=white,fill=rebuild,line width=0.3pt,rounded corners=0.65pt] (7.626666666666667,1.96) rectangle (8.018333333333334,2.14);
\node[anchor=center,inner sep=0pt,text=white,align=center,font={\fontfamily{phv}\fontsize{7.7}{9.09}\selectfont}] at (7.8229999999999995,2.05) {};
\draw[draw=white,fill=rebuild,line width=0.3pt,rounded corners=0.65pt] (8.053333333333333,1.96) rectangle (8.445,2.14);
\node[anchor=center,inner sep=0pt,text=white,align=center,font={\fontfamily{phv}\fontsize{7.7}{9.09}\selectfont}] at (8.249666666666666,2.05) {};
\node[anchor=center,inner sep=0pt,text=ink,align=center,font={\fontfamily{phv}\fontsize{9.3}{10.97}\selectfont\bfseries}] at (7.18,2.76) {$374{,}936\,\times\,2{,}048$};
\node[anchor=center,inner sep=0pt,text=muted,align=center,font={\fontfamily{phv}\fontsize{7.8}{9.20}\selectfont}] at (7.18,3.08) {sequences × tokens};
\draw[draw=rebuild,line width=0.65pt,line join=round,-{Latex[length=3.8pt,width=3.2pt]},shorten >=1pt] (8.7,1.82) -- (9.32,1.82);
\draw[draw=base,fill=basePale,line width=0.45pt,rounded corners=3pt] (5.66,3.6) rectangle (8.7,4.0);
\node[anchor=center,inner sep=0pt,text=base,align=center,font={\fontfamily{phv}\fontsize{8.5}{10.03}\selectfont\bfseries}] at (7.18,3.8000000000000003) {TinyLlama weights};
\node[anchor=center,inner sep=0pt,text=muted,align=center,font={\fontfamily{phv}\fontsize{8.0}{9.44}\selectfont}] at (7.18,4.28) {Pretrained backbone};
\draw[draw=base,line width=0.65pt,line join=round,-{Latex[length=3.8pt,width=3.2pt]},shorten >=1pt] (8.7,3.8) -- (9.32,3.8);
\draw[draw=base,fill=white,line width=0.75pt,rounded corners=4pt] (9.38,1.14) rectangle (13.14,4.54);
\node[anchor=center,inner sep=0pt,text=ink,align=center,font={\fontfamily{phv}\fontsize{8.8}{10.38}\selectfont\bfseries}] at (11.26,1.53) {Continued pretraining};
\draw[draw=train,fill=trainPale,line width=0.55pt,rounded corners=2pt] (9.77,1.93) rectangle (12.75,2.3);
\node[anchor=center,inner sep=0pt,text=train,align=center,font={\fontfamily{phv}\fontsize{8.1}{9.56}\selectfont\bfseries}] at (11.26,2.115) {Trainable LM head};
\draw[draw=base,fill=basePale,line width=0.55pt,rounded corners=2pt] (9.77,2.71) rectangle (11.809999999999999,3.45);
\node[anchor=center,inner sep=0pt,text=base,align=center,font={\fontfamily{phv}\fontsize{8.2}{9.68}\selectfont\bfseries}] at (10.79,3.08) {4-bit\\backbone};
\draw[draw=lora,fill=loraPale,line width=0.55pt,rounded corners=2pt] (12.01,2.71) rectangle (12.75,3.45);
\node[anchor=center,inner sep=0pt,text=lora,align=center,font={\fontfamily{phv}\fontsize{7.4}{8.73}\selectfont\bfseries}] at (12.38,3.08) {LoRA\\$r{=}64$};
\node[anchor=center,inner sep=0pt,text=lora,align=center,font={\fontfamily{phv}\fontsize{9.5}{11.21}\selectfont\bfseries}] at (11.91,3.08) {+};
\draw[draw=train,fill=trainPale,line width=0.55pt,rounded corners=2pt] (9.77,3.85) rectangle (12.75,4.22);
\node[anchor=center,inner sep=0pt,text=train,align=center,font={\fontfamily{phv}\fontsize{7.5}{8.85}\selectfont\bfseries}] at (11.26,4.035) {Trainable embeddings};
\draw[draw=base,line width=0.65pt,line join=round,-{Latex[length=3.8pt,width=3.2pt]},shorten >=1pt] (11.26,3.85) -- (11.26,3.45);
\draw[draw=base,line width=0.65pt,line join=round,-{Latex[length=3.8pt,width=3.2pt]},shorten >=1pt] (11.26,2.71) -- (11.26,2.3);
\node[anchor=center,inner sep=0pt,text=base,align=center,font={\fontfamily{phv}\fontsize{8.3}{9.79}\selectfont\bfseries}] at (11.26,4.76) {Checkpoint 20,002};
\draw[draw=append,fill=white,line width=0.6pt,rounded corners=1.3pt] (14.389999999999999,0.82) rectangle (14.989999999999998,1.4);
\draw[draw=append,fill=white,line width=0.6pt,rounded corners=1.3pt] (14.33,0.8799999999999999) rectangle (14.93,1.46);
\draw[draw=append,fill=white,line width=0.6pt,rounded corners=1.3pt] (14.27,0.94) rectangle (14.87,1.52);
\draw[draw=append,line width=0.55pt,line join=round] (14.42,1.056) -- (14.615,1.056);
\draw[draw=append,line width=0.55pt,line join=round] (14.42,1.1662) -- (14.657,1.1662);
\draw[draw=append,line width=0.55pt,line join=round] (14.42,1.2764) -- (14.584999999999999,1.2764);
\draw[draw=append,line width=0.55pt,line join=round] (14.42,1.3866) -- (14.639,1.3866);
\node[anchor=center,inner sep=0pt,text=append,align=center,font={\fontfamily{phv}\fontsize{9.1}{10.74}\selectfont\bfseries}] at (16.38,1.12) {Instructions};
\node[anchor=center,inner sep=0pt,text=muted,align=center,font={\fontfamily{phv}\fontsize{7.7}{9.09}\selectfont}] at (15.865,1.72) {Deduplicate, 2\% split};
\node[anchor=center,inner sep=0pt,text=muted,align=center,font={\fontfamily{phv}\fontsize{7.35}{8.67}\selectfont}] at (15.865,2.04) {155,136 train / 3,167 val};
\draw[draw=append,line width=0.65pt,line join=round,-{Latex[length=3.8pt,width=3.2pt]},shorten >=1pt] (16.03,2.13) -- (16.03,2.54);
\draw[draw=ink,line width=0.65pt,line join=round,-{Latex[length=3.8pt,width=3.2pt]},shorten >=1pt] (13.14,3.1) -- (14.11,3.1);
\draw[draw=append,fill=appendPale,line width=0.75pt,rounded corners=4pt] (14.15,2.58) rectangle (17.580000000000002,4.54);
\node[anchor=center,inner sep=0pt,text=append,align=center,font={\fontfamily{phv}\fontsize{8.2}{9.68}\selectfont\bfseries}] at (15.865,2.96) {Supervised fine-tuning};
\draw[draw=append,fill=white,line width=0.55pt,rounded corners=1.4pt] (14.48,3.39) rectangle (15.13,3.8400000000000003);
\draw[draw=append,fill=white,line width=0.55pt,rounded corners=1.4pt] (14.540000000000001,3.29) rectangle (15.190000000000001,3.74);
\draw[draw=append,fill=white,line width=0.55pt,rounded corners=1.4pt] (14.6,3.19) rectangle (15.25,3.64);
\node[anchor=center,inner sep=0pt,text=append,align=center,font={\fontfamily{phv}\fontsize{7.6}{8.97}\selectfont}] at (16.45,3.58) {Completion-only\\loss};
\node[anchor=center,inner sep=0pt,text=append,align=center,font={\fontfamily{phv}\fontsize{8.3}{9.79}\selectfont\bfseries}] at (15.865,4.16) {Checkpoint 9,500};
\node[anchor=west,inner sep=0pt,text=muted,align=center,font={\fontfamily{phv}\fontsize{8.0}{9.44}\selectfont}] at (0.45,4.75) {CPT objective: causal language modeling};
\draw[draw=line,fill=panel,line width=0.52pt,rounded corners=5pt] (0,5.35) rectangle (10.4,12.2);
\fill[ink] (0.42,5.75) circle (.17cm);
\node[anchor=center,inner sep=0pt,align=left,text=white,font={\fontfamily{phv}\fontsize{8.4}{9.8}\selectfont\bfseries}] at (0.42,5.75) {b};
\node[anchor=west,inner sep=0pt,align=left,text=ink,font={\fontfamily{phv}\fontsize{10.1}{11.8}\selectfont\bfseries}] at (0.76,5.75) {Evaluating the model checkpoints};
\draw[draw=line,fill=panel,line width=0.52pt,rounded corners=5pt] (10.65,5.35) rectangle (18,12.2);
\fill[ink] (11.07,5.75) circle (.17cm);
\node[anchor=center,inner sep=0pt,align=left,text=white,font={\fontfamily{phv}\fontsize{8.4}{9.8}\selectfont\bfseries}] at (11.07,5.75) {c};
\node[anchor=west,inner sep=0pt,align=left,text=ink,font={\fontfamily{phv}\fontsize{10.1}{11.8}\selectfont\bfseries}] at (11.41,5.75) {Vocabulary compatibility};
\node[anchor=west,inner sep=0pt,align=left,text=muted,font={\fontfamily{phv}\fontsize{8.5}{9.9}\selectfont}] at (0.44,6.21) {Sindhi and English scores by checkpoint};
\node[anchor=west,inner sep=0pt,align=left,text=muted,font={\fontfamily{phv}\fontsize{8.5}{9.9}\selectfont}] at (11.09,6.21) {Tokenizer probes only};
\draw[draw=line,fill=white,line width=0.52pt,rounded corners=3pt] (0.42,6.57) rectangle (9.97,10.18);
\draw[draw=base,fill=basePale,line width=0.52pt,rounded corners=3pt] (4.55,6.75) rectangle (5.95,7.21);
\node[anchor=center,inner sep=0pt,align=left,text=base,font={\fontfamily{phv}\fontsize{8.5}{9.9}\selectfont\bfseries}] at (5.25,6.98) {Base};
\draw[draw=rebuild,fill=rebuildPale,line width=0.52pt,rounded corners=3pt] (6.52,6.75) rectangle (7.92,7.21);
\node[anchor=center,inner sep=0pt,align=left,text=rebuild,font={\fontfamily{phv}\fontsize{8.5}{9.9}\selectfont\bfseries}] at (7.22,6.98) {CPT};
\draw[draw=append,fill=appendPale,line width=0.52pt,rounded corners=3pt] (8.4,6.75) rectangle (9.8,7.21);
\node[anchor=center,inner sep=0pt,align=left,text=append,font={\fontfamily{phv}\fontsize{8.5}{9.9}\selectfont\bfseries}] at (9.1,6.98) {SFT};
\draw[draw=line,line width=0.38pt] (0.66,7.34) -- (9.76,7.34);
\node[anchor=west,inner sep=0pt,align=left,text=ink,font={\fontfamily{phv}\fontsize{8.4}{9.8}\selectfont}] at (0.73,7.74) {News probe macro F1};
\node[anchor=center,inner sep=0pt,align=left,text=ink,font={\fontfamily{phv}\fontsize{8.7}{10.2}\selectfont}] at (5.25,7.74) {0.8605};
\node[anchor=center,inner sep=0pt,align=left,text=ink,font={\fontfamily{phv}\fontsize{8.7}{10.2}\selectfont}] at (7.22,7.74) {0.9257};
\node[anchor=center,inner sep=0pt,align=left,text=ink,font={\fontfamily{phv}\fontsize{8.7}{10.2}\selectfont}] at (9.1,7.74) {0.9298};
\node[anchor=west,inner sep=0pt,align=left,text=ink,font={\fontfamily{phv}\fontsize{8.4}{9.8}\selectfont}] at (0.73,8.32) {Sentiment probe macro F1};
\node[anchor=center,inner sep=0pt,align=left,text=ink,font={\fontfamily{phv}\fontsize{8.7}{10.2}\selectfont}] at (5.25,8.32) {0.7066};
\node[anchor=center,inner sep=0pt,align=left,text=ink,font={\fontfamily{phv}\fontsize{8.7}{10.2}\selectfont}] at (7.22,8.32) {0.7927};
\node[anchor=center,inner sep=0pt,align=left,text=ink,font={\fontfamily{phv}\fontsize{8.7}{10.2}\selectfont}] at (9.1,8.32) {0.7988};
\node[anchor=west,inner sep=0pt,align=left,text=ink,font={\fontfamily{phv}\fontsize{8.4}{9.8}\selectfont}] at (0.73,8.9) {Factual QA token F1};
\node[anchor=center,inner sep=0pt,align=left,text=ink,font={\fontfamily{phv}\fontsize{8.7}{10.2}\selectfont}] at (5.25,8.9) {0.0000};
\node[anchor=center,inner sep=0pt,align=left,text=ink,font={\fontfamily{phv}\fontsize{8.7}{10.2}\selectfont}] at (7.22,8.9) {0.1361};
\node[anchor=center,inner sep=0pt,align=left,text=ink,font={\fontfamily{phv}\fontsize{8.7}{10.2}\selectfont}] at (9.1,8.9) {0.2406};
\node[anchor=west,inner sep=0pt,align=left,text=ink,font={\fontfamily{phv}\fontsize{8.4}{9.8}\selectfont}] at (0.73,9.54) {HellaSwag norm. acc., \%};
\node[anchor=center,inner sep=0pt,align=left,text=ink,font={\fontfamily{phv}\fontsize{8.7}{10.2}\selectfont}] at (5.25,9.54) {60.7};
\node[anchor=center,inner sep=0pt,align=left,text=ink,font={\fontfamily{phv}\fontsize{8.7}{10.2}\selectfont}] at (7.22,9.54) {28.9};
\node[anchor=center,inner sep=0pt,align=left,text=ink,font={\fontfamily{phv}\fontsize{8.7}{10.2}\selectfont}] at (9.1,9.54) {28.7};
\draw[draw=line,fill=basePale,line width=0.52pt,rounded corners=3pt] (0.43,10.47) rectangle (9.97,11.79);
\node[anchor=west,inner sep=0pt,align=left,text=ink,font={\fontfamily{phv}\fontsize{8.9}{10.4}\selectfont\bfseries}] at (0.7,10.78) {Generation after supervised fine-tuning};
\node[anchor=west,inner sep=0pt,align=left,text=ink,font={\fontfamily{phv}\fontsize{8.4}{9.8}\selectfont}] at (0.7,11.25) {Translation 7.61 chrF++\quad Transliteration 8.09 chrF++};
\draw[draw=line,fill=white,line width=0.52pt,rounded corners=3pt] (11.05,6.57) rectangle (17.59,9.06);
\node[anchor=west,inner sep=0pt,align=left,text=ink,font={\fontfamily{phv}\fontsize{8.2}{9.6}\selectfont\bfseries}] at (11.3,6.96) {Vocabulary};
\node[anchor=east,inner sep=0pt,align=left,text=ink,font={\fontfamily{phv}\fontsize{8.2}{9.6}\selectfont\bfseries}] at (14.78,6.96) {Entries};
\node[anchor=east,inner sep=0pt,align=left,text=ink,font={\fontfamily{phv}\fontsize{8.2}{9.6}\selectfont\bfseries}] at (17.35,6.96) {Original IDs kept};
\draw[draw=line,line width=0.38pt] (11.25,7.25) -- (17.4,7.25);
\node[anchor=west,inner sep=0pt,align=left,text=base,font={\fontfamily{phv}\fontsize{8.5}{9.9}\selectfont\bfseries}] at (11.3,7.55) {Original};
\node[anchor=east,inner sep=0pt,align=left,text=ink,font={\fontfamily{phv}\fontsize{8.5}{9.9}\selectfont}] at (14.78,7.55) {32,000};
\node[anchor=east,inner sep=0pt,align=left,text=ink,font={\fontfamily{phv}\fontsize{8.5}{9.9}\selectfont}] at (17.35,7.55) {32,000};
\node[anchor=west,inner sep=0pt,align=left,text=rebuild,font={\fontfamily{phv}\fontsize{8.5}{9.9}\selectfont\bfseries}] at (11.3,8.11) {Rebuilt};
\node[anchor=east,inner sep=0pt,align=left,text=ink,font={\fontfamily{phv}\fontsize{8.5}{9.9}\selectfont}] at (14.78,8.11) {42,681};
\node[anchor=east,inner sep=0pt,align=left,text=ink,font={\fontfamily{phv}\fontsize{8.5}{9.9}\selectfont}] at (17.35,8.11) {1};
\node[anchor=west,inner sep=0pt,align=left,text=append,font={\fontfamily{phv}\fontsize{8.5}{9.9}\selectfont\bfseries}] at (11.3,8.67) {Append-only};
\node[anchor=east,inner sep=0pt,align=left,text=ink,font={\fontfamily{phv}\fontsize{8.5}{9.9}\selectfont}] at (14.78,8.67) {42,681};
\node[anchor=east,inner sep=0pt,align=left,text=ink,font={\fontfamily{phv}\fontsize{8.5}{9.9}\selectfont}] at (17.35,8.67) {32,000};
\node[anchor=west,inner sep=0pt,align=left,text=ink,font={\fontfamily{phv}\fontsize{8.8}{10.3}\selectfont\bfseries}] at (11.1,9.55) {Three checks};
\node[anchor=west,inner sep=0pt,align=left,text=ink,font={\fontfamily{phv}\fontsize{8.25}{9.7}\selectfont}] at (11.1,10.02) {Token counts for the same input};
\node[anchor=west,inner sep=0pt,align=left,text=ink,font={\fontfamily{phv}\fontsize{8.25}{9.7}\selectfont}] at (11.1,10.48) {Exact reconstruction after decoding};
\node[anchor=west,inner sep=0pt,align=left,text=ink,font={\fontfamily{phv}\fontsize{8.25}{9.7}\selectfont}] at (11.1,10.94) {Token identity at each embedding row};
\node[anchor=west,inner sep=0pt,align=left,text=muted,font={\fontfamily{phv}\fontsize{8.0}{9.4}\selectfont}] at (11.1,11.64) {300 Sindhi excerpts / 3,000 English words};
\end{tikzpicture}%
}
\caption{SindhiLLM training and evaluation. Panel a follows corpus preparation, CPT and instruction tuning. Panel b reports news and sentiment macro F1 from supervised probes, factual QA from generated answers and HellaSwag normalized accuracy. Panel c compares vocabulary compatibility on tokenization alone. Both adapted checkpoints used Rebuilt.}
\label{fig:methodology}
\end{figure*}
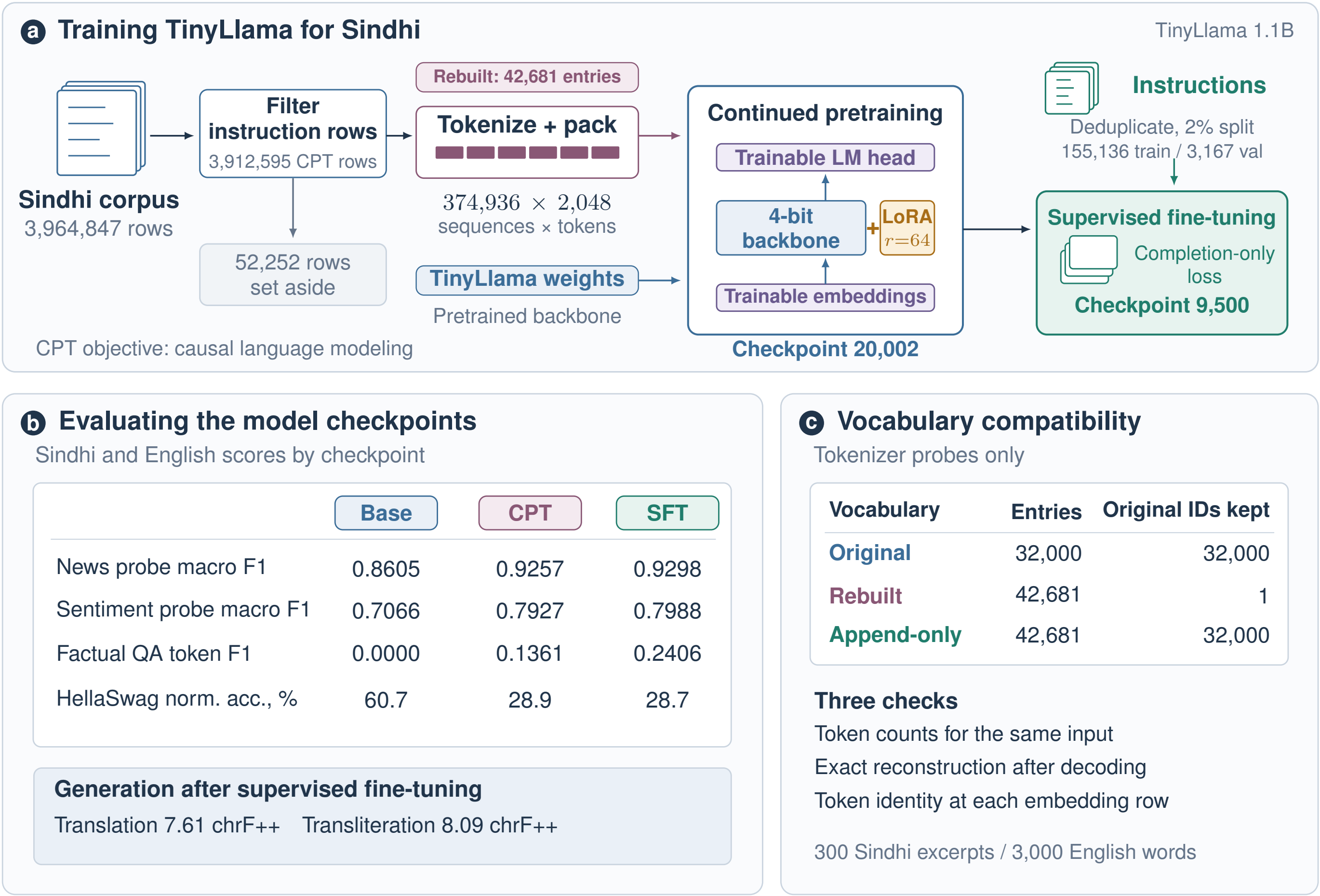

Figure~\ref{fig:methodology} follows the training stages and the evaluation of their checkpoints. CPT and SFT used the project tokenizer \artifact{sindhi-tinyllama-tokenizer} \cite{hftok}. A separate comparison tested the compatibility of Rebuilt and Append-only with Original on identical text. Only Rebuilt was used in the adaptation runs.

\subsection{Continued Pretraining and Supervised Fine-Tuning}
\noindent\artifact{TinyLlama-1.1B-intermediate-step-1431k-3T} is the checkpoint named in the CPT recipe \cite{tinyllamatok}. Unsloth loads a model quantized to four bits \cite{unsloth,qlora2023}. Low-rank adaptation, or LoRA, updates the attention and feedforward projections \cite{lora2021}. The input embeddings and output head also receive gradient updates. Existing rows keep their pretrained values by index. New rows start from the mean of the original rows plus random noise. Training uses the causal language modeling objective on the packed corpus. The recipe specifies one NVIDIA RTX 3090.

SFT starts from CPT checkpoint 20,002, formats instructions as Zephyr conversations and applies the loss to answer tokens. Table~\ref{tab:setup} gives the optimization settings \cite{trainingrecord}. The CPT run using LoRA logged a training loss of 2.9447 at step 20,000. SFT completed two epochs with mean training loss 1.9842 and validation loss 2.5436. The benchmark evaluated SFT checkpoint 9,500. Appendix~\ref{app:records} reconciles the evaluated stages with the training records and identifies the unresolved batch size and backbone identity.

\begin{table}[!t]
\centering\footnotesize
\caption{Training settings and checkpoint records. The two learning rates apply to adapters and to embeddings plus the output head, respectively.}
\label{tab:setup}
\begin{tabularx}{\columnwidth}{@{}Yll@{}}\toprule
Setting & CPT & SFT \\\midrule
Optimizer & 8-bit AdamW & 8-bit AdamW \\
Learning rate, adapters & $2\times10^{-4}$ & $1\times10^{-4}$ \\
Learning rate, dense rows & $2\times10^{-5}$ & $1\times10^{-5}$ \\
Schedule & Linear & Cosine \\
Warmup & 200 steps & 3\% of steps \\
Microbatch $\times$ accumulation, recipe & $1\times32$ & $2\times16$ \\
Effective batch, recipe & 32 sequences & 32 examples \\
Seed & 3407 & 3407 \\
LoRA rank / scaling & 64 / 128 & 64 / 128 \\
Maximum sequence length & 2,048 & 2,048 \\
Epochs recorded & 1.707 at step 20,002 & 2.000 at finish \\
Training target & 20,000 steps & 2 epochs \\
Evaluated checkpoint & 20,002 & 9,500 \\\bottomrule
\end{tabularx}
\end{table}

\subsection{Classification from Frozen Representations and Prompts}\label{sec:classification}
For the frozen representation probe, each checkpoint encodes up to 256 tokens of an input. The final hidden states are averaged over nonpadding tokens to obtain one vector. For each task and checkpoint, logistic regression is fitted on labeled training vectors and predicts a class for each test vector. Only the classifier is fitted. TinyLlama's parameters stay fixed, and it generates no answer. The reported macro F1 is averaged over classifier seeds 13, 21 and 34 \cite{belinkovprobe,benchprotocol}.

For prompted classification, a Sindhi instruction presents the input and the allowed labels, and the checkpoint generates an answer without a fitted classifier or labeled demonstrations \cite{liuprompt,benchprotocol}. News labels are in Sindhi. Sentiment and NLI labels are in English. The scorer searches the answer for a permitted label string. An unrecognized answer is scored as \emph{other}, which enters the macro F1 average whenever predicted \cite{benchprotocol,skf1}. Each task has 200 prompts. News uses a separately drawn holdout, while sentiment and NLI use subsets of the probe test splits. The protocols differ in supervision and item selection.

\subsection{Generation, Language Modeling, and English Retention}
Factual QA uses whitespace token F1 and exact match. Translation and transliteration use mean sentence level chrF++, a character and word overlap metric \cite{chrf}. Token perplexity and bits per byte, abbreviated BPB, are computed on the 500 news documents. A separate 200-document sample measures tokens per word \cite{trainingrecord}.

For English retention, the EleutherAI Language Model Evaluation Harness \cite{harness} scored HellaSwag \cite{hella} and PIQA \cite{piqa} with ten demonstrations each, the Easy and Challenge splits of the AI2 Reasoning Challenge \cite{arc} with 25, and WinoGrande \cite{wino}, MMLU \cite{mmlu}, and GSM8K \cite{gsm} with five each. HellaSwag, PIQA and both ARC splits use length normalized accuracy. WinoGrande and MMLU use accuracy, and GSM8K uses exact match with flexible answer extraction.

\subsection{Tokenizer Construction and Compatibility}
For the main comparison, 10,681 strings present in Rebuilt but absent from Original were selected by the presence of Arabic script. Candidates were ranked by script character count, then by string length, with lexical order breaking ties. Adding the highest ranked strings to Original produced Append-only. A random scan of 20,000 corpus rows supplied frequent Latin script words and Sindhi excerpts. The English list included 3,000 distinct words, each encoded separately. The 300 Sindhi excerpts had at least 40 characters and at least 50\% script characters among nonspace characters. Each excerpt was capped at 500 characters. The mean paired ratio averages the candidate's token count divided by Original's count separately for each item. A size sweep used the first 50 excerpts and prefixes of the same ranked list.

A second experiment varied numeric IDs, byte fallback, unknown token fusion and candidate selection. Its Append-only variant sampled candidates with seed 20260922. Segmentation agreement required identical sequences of token strings on 148 English probes. For a candidate $T$ and Original $O$, reusing embeddings by index requires $v_i^T=v_i^O$ for $0\leq i<32{,}000$, where $v_i$ is the token string at index $i$. Exact reconstruction requires $D\circ E=\mathrm{id}$ on the tested inputs, where $E$ encodes and $D$ decodes. These tests used the input as supplied, including repeated whitespace and unsupported characters, with no added special tokens \cite{tinyllamatok,sentencepiece2018}. Appendix~\ref{app:protocol} gives the evaluation protocol. The supplemental notebooks contain the probes and decoded outputs \cite{projectnotebooks}.

\section{Results}

\subsection{Sindhi Classification}
\begin{figure}[t]\centering
\includegraphics[width=\columnwidth]{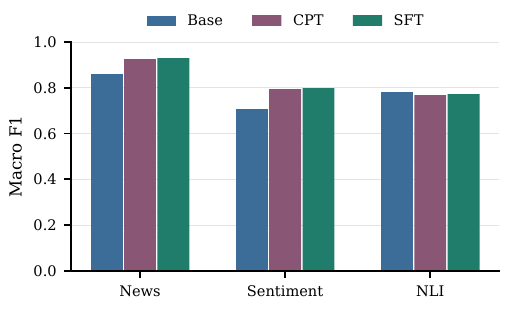}
\caption{Macro F1 for classifiers fitted to frozen representations of each checkpoint. The input to TinyLlama is capped at 256 tokens. Table~\ref{tab:probes} also gives the separate scores for generating labels from prompts.}
\label{fig:probes}
\end{figure}

The three model stages are Base, CPT checkpoint 20,002 and SFT checkpoint 9,500. With a fitted probe, news macro F1 rose from 0.8605 to 0.9257 at CPT and to 0.9298 at SFT. Sentiment rose from 0.7066 to 0.7927 and then 0.7988. About 94\% of the total news gain and 93\% of the sentiment gain were present by CPT. NLI fell from 0.7823 to 0.7649 and recovered only to 0.7716. Figure~\ref{fig:probes} plots these probe results. Table~\ref{tab:probes} gives both evaluations at each stage \cite{benchprotocol}.

When prompted for a label, the SFT checkpoint produced a recognizable topic on 47 of 200 news articles. Forty were correct, giving 0.2000 accuracy and 0.1455 macro F1. On sentiment and NLI, none of the 200 replies per task contained a recognizable label. For example, the sentiment reply to a statement expressing pride in Sindh's ancient civilization repeated the statement. Its reference label was \emph{Positive}. The zero score records a failure to return the requested labels under this prompt and scoring rule \cite{benchprotocol}.

\begin{table}[t]\centering\footnotesize
\caption{Sindhi classification macro F1 by checkpoint and evaluation method. Probe scores average three classifier seeds. Each prompted score uses 200 generated replies.}
\label{tab:probes}
\begin{tabular*}{\columnwidth}{@{\extracolsep{\fill}}lrrrr@{}}\toprule
Task & Test items & Base & CPT & SFT \\\midrule
\multicolumn{5}{@{}l}{\textit{Linear classifier fitted to frozen representations}}\\[1pt]
News & 203 & 0.8605 & 0.9257 & 0.9298 \\
Sentiment & 884 & 0.7066 & 0.7927 & 0.7988 \\
NLI & 10,000 & 0.7823 & 0.7649 & 0.7716 \\\midrule
\multicolumn{5}{@{}l}{\textit{Label generated from a prompt}}\\[1pt]
News & 200 & 0.0000 & 0.0000 & 0.1455 \\
Sentiment & 200 & 0.0000 & 0.0000 & 0.0000 \\
NLI & 200 & 0.0000 & 0.0000 & 0.0000 \\\bottomrule
\end{tabular*}
\end{table}

\subsection{Sindhi Generation}
Factual question answering rose from zero token F1 at Base to 0.1361 at CPT and 0.2406 at SFT. Exact match remained zero on all 99 items in Table~\ref{tab:qa}. The benchmark counted Arabic-script characters among nonspace answer characters. Their mean share rose from 0.72 at CPT to 0.94 at SFT. A response in the expected script could still give the wrong fact. The QA collection also entered corpus preparation. Which evaluation questions reached instruction training remains unknown. Appendix~\ref{app:records} traces one answer \cite{qadata,trainingrecord}.

Translation and transliteration showed their largest increases after instruction tuning. English to Sindhi translation rose from 0.0031 chrF++ at CPT to 7.6133 at SFT. Roman to Sindhi transliteration rose from zero to 8.0938 chrF++. Both are low scores on the 100-point scale in Table~\ref{tab:chrf}.

\begin{table}[t]\centering\footnotesize
\caption{Sindhi factual QA on 99 items. Both metrics range from 0 to 1.}
\label{tab:qa}
\begin{tabular}{@{}lrrr@{}}\toprule
Metric & Base & CPT & SFT \\\midrule
Token F1 & 0.0000 & 0.1361 & 0.2406 \\
Exact match & 0.0000 & 0.0000 & 0.0000 \\\bottomrule
\end{tabular}
\end{table}

\begin{table}[t]\centering\footnotesize
\caption{Mean sentence level chrF++ on a scale from 0 to 100. Each task has 200 test pairs.}
\label{tab:chrf}
\begin{tabular}{@{}lrrr@{}}\toprule
Task & Base & CPT & SFT \\\midrule
English to Sindhi translation & 0.3766 & 0.0031 & 7.6133 \\
Roman to Sindhi transliteration & 0.0005 & 0.0000 & 8.0938 \\\bottomrule
\end{tabular}
\end{table}

\subsection{English Retention}
\begin{figure*}[t]\centering
\includegraphics[width=\textwidth]{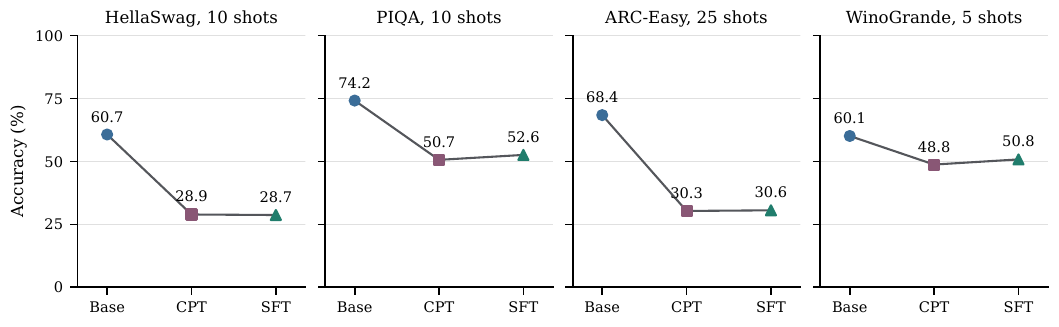}
\caption{English benchmark scores in percent. HellaSwag, PIQA and ARC-Easy use length normalized accuracy. WinoGrande uses accuracy. Points are the Base, CPT and SFT checkpoints in order.}
\label{fig:english}
\end{figure*}

HellaSwag fell from 60.7\% at Base to 28.9\% after CPT, PIQA from 74.2\% to 50.7\%, ARC-Easy from 68.4\% to 30.3\%, and WinoGrande from 60.1\% to 48.8\% in Fig.~\ref{fig:english}. For context, random guessing gives 25\% on four-choice HellaSwag, approximately 25\% on ARC-Easy, and 50\% on binary WinoGrande \cite{hella,arc,wino}. The Base and CPT checkpoints differ in training exposure, model weights and the vocabulary used to encode the inputs. Their scores do not identify how much any one change contributed. Table~\ref{tab:english} gives the remaining English results \cite{trainingrecord}.

\begin{table}[t]\centering\footnotesize
\caption{Additional English benchmark scores in percent. GSM8K uses exact match with flexible answer extraction.}
\label{tab:english}
\begin{tabular}{@{}lrrrr@{}}\toprule
Task & Shots & Base & CPT & SFT \\\midrule
ARC-Challenge & 25 & 36.95 & 22.35 & 21.50 \\
MMLU & 5 & 25.72 & 24.74 & 25.40 \\
GSM8K & 5 & 2.12 & 1.21 & 1.97 \\\bottomrule
\end{tabular}
\end{table}

\subsection{Language Modeling}
CPT perplexity is 28.6 per scored token, while 0.69 BPB expresses the same loss over 884,401 original UTF-8 bytes for 125,348 scored tokens. With mean loss 3.3530 nats per token, $\exp{3.3530}=28.59$ and $\frac{3.3530\times125{,}348}{884{,}401\,\ln 2}=0.686$. Table~\ref{tab:lm} reports all three checkpoints. On the separate 200-document sample, Original encoded 5.20 tokens per word and Rebuilt encoded 1.22. Silent character deletion can reduce the number of symbols scored while the byte denominator still includes their original text. The BPB decrease therefore cannot establish improved prediction of the full text. Both news sources also occur in corpus preparation. Table~\ref{tab:overlap} documents this additional limitation.

\begin{table}[t]\centering\footnotesize
\caption{Recorded language modeling diagnostics on 500 Sindhi news documents. Token perplexity has a different prediction vocabulary at Base and CPT.}
\label{tab:lm}
\begin{tabular}{@{}lrrr@{}}\toprule
Stage & Scored tokens & Token perplexity & BPB \\\midrule
Base & 537,033 & 29.3126 & 2.9593 \\
CPT & 125,348 & 28.5887 & 0.6856 \\
SFT & 125,348 & 70.4346 & 0.8700 \\\bottomrule
\end{tabular}
\end{table}

\subsection{Token Cost and Vocabulary Compatibility}
Append-only retained all 32,000 original IDs. It produced the same token count as Original on every English word tested and reduced the mean paired Sindhi count by 13.6\%. Across the 300 excerpts, the mean count fell from 188.18 to 163.08 tokens. Rebuilt reduced the paired Sindhi ratio further, to 0.2439, but increased token counts for 62.17\% of the English words. Only 4,733 original strings occurred anywhere in its vocabulary, and only one retained its original ID. Table~\ref{tab:controlled} reports token counts and paired ratios. Averaging the itemwise ratios gives each excerpt equal weight.

\begin{table}[t]\centering\footnotesize
\caption{Tokenizer results on 3,000 English words and 300 Sindhi excerpts of up to 500 characters. Paired ratios use Original as the reference.}
\label{tab:controlled}
\begin{tabularx}{\columnwidth}{@{}Yrrr@{}}\toprule
Measure & Original & Rebuilt & Append-only \\\midrule
Vocabulary entries & 32,000 & 42,681 & 42,681 \\
Original IDs retained & 32,000 & 1 & 32,000 \\
Original strings retained, \% & 100.00 & 14.79 & 100.00 \\
Mean tokens per English word & 1.3263 & 2.1743 & 1.3263 \\
English paired ratio & 1.0000 & 1.7890 & 1.0000 \\
English words with an increase, \% & 0.00 & 62.17 & 0.00 \\
Mean tokens per Sindhi excerpt & 188.180 & 46.243 & 163.083 \\
Sindhi paired ratio & 1.0000 & 0.2439 & 0.8642 \\\bottomrule
\end{tabularx}
\end{table}

\begin{figure*}[t]\centering
\includegraphics[width=\textwidth]{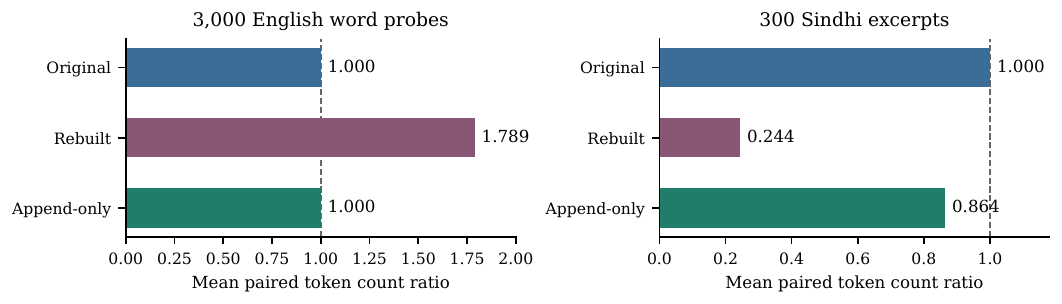}
\caption{Mean paired token count ratios relative to Original. The vertical reference is 1. Both adapted vocabularies have 42,681 entries. Table~\ref{tab:diagnostics} shows information loss on separate reconstruction probes.}
\label{fig:controls}
\end{figure*}

\begin{figure}[t]\centering
\includegraphics[width=\columnwidth]{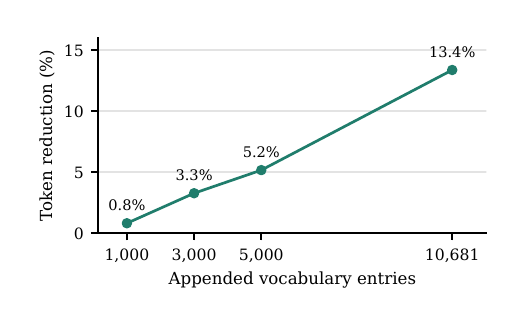}
\caption{Sindhi token reduction for Append-only relative to Original on a fixed subset of 50 excerpts. Each point adds a longer prefix of the ranked candidate list.}
\label{fig:sweep}
\end{figure}

Furthermore, Fig.~\ref{fig:controls} shows the cost on each language, while Fig.~\ref{fig:sweep} isolates the effect of adding more candidates in rank order. On the 50 excerpts used in the sweep, the mean reduction rose from 0.8\% with 1,000 additions to 13.4\% with 10,681. The latter value refers to the smaller sample. The 13.6\% estimate uses all 300 excerpts.

\subsection{Segmentation, Reconstruction, and Embedding Rows}
Permuting IDs while holding token strings and merge rules fixed preserved the complete segmentation of all 148 English probes. Disabling byte fallback or unknown token fusion also preserved their segmentation. With Rebuilt, all 148 sequences of token strings differed from Original even though only 64 words grew longer, 80 kept their token count, and four became shorter. Table~\ref{tab:components} shows why a count alone can miss a change in the input representation.

\begin{table}[t]\centering\footnotesize
\caption{Component tests on 148 English words. Exact agreement compares the complete sequence of token strings with Original. Here Append-only uses randomly selected candidates.}
\label{tab:components}
\begin{tabularx}{\columnwidth}{@{}Yrr@{}}\toprule
Configuration & Mean tokens & Exact agreement, \% \\\midrule
Original & 1.0608 & 100.0 \\
ID permutation only & 1.0608 & 100.0 \\
Byte fallback disabled & 1.0608 & 100.0 \\
Unknown token fusion disabled & 1.0608 & 100.0 \\
Both flags disabled & 1.0608 & 100.0 \\
Append-only & 1.0608 & 100.0 \\
Rebuilt & 1.5878 & 0.0 \\\bottomrule
\end{tabularx}
\end{table}

In contrast, Rebuilt also altered decoded text. Its whitespace pretokenizer and WordPiece decoder inserted spaces inside some English words. With fallback disabled and no unknown token configured in the BPE model, it silently dropped an unsupported character. Table~\ref{tab:diagnostics} gives exact examples. The same vocabulary assigned IDs 0 and 1 to \code{<s>} and \code{<pad>}, where Original used \code{<unk>} and \code{<s>}. Retaining the embedding rows by index therefore gave different tokens the same initial parameters. The embeddings and output head remained trainable during adaptation.

\begin{table}[t]\centering\footnotesize
\caption{Rebuilt reconstruction examples. The Sindhi pair shows the same words before and after decoding. The input contains a line break.}
\label{tab:diagnostics}
\begin{tabularx}{\columnwidth}{@{}YY@{}}\toprule
Input & Decoded output or behavior \\\midrule
\texttt{Hello world!} & Exact reconstruction \\
\texttt{tokenizer compatibility} within a sentence & \texttt{token izer comp at ibility} \\
\includegraphics[height=18pt]{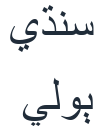} & \includegraphics[height=9pt]{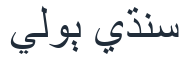} \\
Two spaces between Sindhi words & One space retained \\
U+1F9EA, Sindhi text, U+1F916 & U+1F9EA dropped, U+1F916 retained, no unknown token emitted \\\bottomrule
\end{tabularx}
\end{table}

\section{Discussion}
Most of the news and sentiment gains were already present at CPT when a trained classifier read the hidden states. Prompting the same checkpoints tested their ability to produce a recognizable label in response to an instruction. A high probe score was compatible with difficulty returning a label that the prompt scorer could recognize. The 256-token probe limit also covers different amounts of raw text under the two tokenizers. Generation improved on translation and transliteration after SFT, but both scores remained below 9 chrF++ out of 100 \cite{benchprotocol,trainingrecord}.

Rebuilt changed the token assigned to 31,999 of the 32,000 inherited indices. Append-only preserved every assignment \cite{projectnotebooks}. The English scores come from one adaptation run with Rebuilt. To isolate a vocabulary effect, Original, Rebuilt and Append-only would each require CPT from identical starting weights under a common corpus, optimizer and token budget, with a specified embedding initialization rule. Reporting the raw bytes seen would reveal differences in text exposure \cite{tejaswi2024}.

\section{Limitations}
The clearest risks of training and evaluation overlap concern news language modeling and factual QA. The 500 news articles come from two sources in the corpus collection, and 98 rows from the 99-item QA source were retained before instruction filtering and splitting. Repeated examples could lower measured news perplexity or raise QA scores relative to performance on unseen text \cite{sainzcontamination,leededupe}. Final training membership and the size of either effect remain unknown. The sentiment dataset card also identifies Kawish and Awami Awaz, both present in corpus preparation \cite{sentdata,projectnotebooks}. This establishes shared newspaper sources. Exact sentence reuse remains unverified. Daily Wakka supplies the separate news classification task. Table~\ref{tab:overlap} gives the evidence. Other limitations include a single training trajectory, uncertainty in the starting weights and resumed batch size, missed language modeling targets at window boundaries, the default ROUGE tokenizer's removal of Sindhi letters \cite{rougetokenizer}, and the absence of human ratings for generation. The tokenizer probes cover selected inputs, and the component experiment used a different, order-biased sample.

\section{Ethical Considerations}
Public web text can contain personal information \cite{carlini2021}. The factual error in Appendix~\ref{app:records} illustrates the need for human review of generated Sindhi answers.

\section{Conclusion}
Most of the improvement in the frozen news and sentiment probes appeared by CPT. The NLI probe remained below its pretrained baseline. When SFT checkpoint 9,500 generated labels directly, news macro F1 was 0.1455 and sentiment and NLI both scored zero. Translation and transliteration reached 7.61 and 8.09 chrF++, and factual QA reached 0.2406 token F1 with zero exact matches. Shared source collections limit what news perplexity and factual QA establish about unseen text. The sentiment source also draws on newspapers used in corpus preparation. HellaSwag normalized accuracy fell from 60.7\% to 28.9\% after CPT. Since vocabulary and weights changed together, the experiment leaves the cause of that decline unresolved. Rebuilt compressed Sindhi text on the 200-document sample and retained one original token ID. Evaluated without model training, the equally large Append-only vocabulary preserved all 32,000 original IDs and used 13.6\% fewer tokens than Original on average across 300 Sindhi excerpts.

\section*{Data and Code Availability}
The supplement contains the measurement tables, per-item prompted predictions, tokenizer notebooks, training records and scripts for Figures~\ref{fig:probes} through~\ref{fig:sweep} \cite{projectnotebooks,trainingrecord,benchprotocol}. Appendix~\ref{app:protocol} describes the compatibility tests. Both training repositories are private. The archive identifies the datasets and checkpoints. Access to raw corpora and weights depends on the respective repositories.

\bibliographystyle{IEEEtran}
\bibliography{references}

\onecolumn
\appendices
\section{Checkpoint Lineage and Evaluation Data}\label{app:records}
\subsection{Which model produced each score?}
Base is the 32,000-entry TinyLlama comparator. The requested checkpoint is named in Section~\ref{sec:method}. Both the adapter metadata and evaluation records identify \artifact{unsloth/tinyllama-bnb-4bit} as the loaded backbone. Whether the two identifiers resolve to identical starting weights remains unverified. The CPT results use step 20,002. The SFT training summary records a restart from step 2,750 and completion at two epochs. The SFT results use step 9,500. The per-device CPT batch size is one in the checked-in recipe and four in the saved trainer state. These records establish checkpoint lineage but leave the effective training exposure after resumption uncertain.

\subsection{What can be verified about training and evaluation overlap?}
Table~\ref{tab:overlap} traces each benchmark to its source using the corpus counts, the instruction preparation script and the benchmark loaders \cite{projectnotebooks,trainingrecord,benchprotocol}. The final training rows and the exact news document cache used for scoring were unavailable for a complete item-level comparison. Within-corpus deduplication and a seeded validation split do not establish independence from external test items \cite{sainzcontamination,leededupe}.

\begin{table}[!h]
\caption{Source overlap and the scope of the corresponding scores. Row counts refer to the assembled corpus before its CPT and instruction split.}
\label{tab:overlap}\centering\small
\begin{tabularx}{\linewidth}{@{}p{0.19\linewidth}YY@{}}\toprule
Evaluation & Source trace & Interpretation \\\midrule
News language modeling, 500 articles &
The loader samples the training splits of Awami Awaz and Sindh Express. The collection log retains 8,345 and 2,288 rows from those same sources \cite{newsarchive,projectnotebooks}. &
Source overlap is confirmed. Without the saved article list and final training rows, the exact and near-duplicate counts remain unknown. \\[3pt]
News classification, 203 probe articles and 200 prompts &
Daily Wakka supplies a stratified probe split and a separately sampled prompt holdout. Its source differs from the two used for language modeling \cite{newsdata,benchprotocol}. &
Probe test articles were held out of classifier fitting. Either set could contain stories duplicated elsewhere in the language model corpus. \\[3pt]
Factual question answering, 99 items &
The benchmark scores the source's 99-row training split. The collection log retains 98 rows from it, and the SFT preparation script accepts its source tag \cite{qadata,trainingrecord}. &
The 98 rows precede filtering, instruction parsing, deduplication and splitting. Their membership in the final SFT training set is unverified. \\[3pt]
Sentiment, 884 probe items and 200 prompts &
The dataset card names Kawish and Awami Awaz as source newspapers. Both appear in the collection log. The sentiment dataset also contains augmented sentences \cite{sentdata,projectnotebooks}. &
Publisher overlap is documented. The source of each test sentence and its presence in the training data remain unverified. \\[3pt]
Translation and transliteration, 200 pairs each &
Translation uses a seeded holdout from the source training split. Transliteration samples the published test split \cite{transdata,romandata,benchprotocol}. &
These labels identify the benchmark splits. Overlap with the final adaptation corpus was not measured. \\\bottomrule
\end{tabularx}
\end{table}

One item illustrates the distinction. The benchmark asks for the capital of Sindh. The same question appears in the SFT repository's chat-format example, labeled as an example. At step 9,500 the generated answer names Hyderabad, while the reference names Karachi. It received token F1 of 0.48 and exact match of zero. The example establishes a shared question and shows how word overlap can reward a factually wrong answer. Its participation in a gradient update remains unknown \cite{trainingrecord}.

\section{Tokenizer Evaluation Protocol}\label{app:protocol}
Use the same raw strings for each tokenizer and disable automatic special tokens. For each string, divide the candidate's token count by Original's count, then average these per-string ratios. This gives each of the 300 Sindhi excerpts equal weight. Report English fragmentation separately as the proportion of the 3,000 isolated words whose token count increases. The 200-document tokens-per-word diagnostic uses a separate sample and a different denominator.

For reconstruction, decode the resulting IDs and compare the full string with the input, including internal spaces, newlines and unsupported characters. Record the input and decoded output for each failure. For embedding compatibility, compare the token strings at every index from 0 through 31,999. A segmentation test compares sequences of token strings, whereas an embedding lookup depends on their numeric IDs. The supplement includes the executed notebooks for these tests, the individual reconstruction probes and a script for repeating the checks on a supplied tokenizer file.

\end{document}